%% file: main.tex
\documentclass[a4paper,fleqn]{cas-dc}

\usepackage[numbers]{natbib}
\usepackage{amsmath}
\usepackage{subcaption}
\usepackage{makecell}
\usepackage{adjustbox}
\usepackage{tabularx}
\usepackage{todonotes}
\usepackage{array, multirow, boldline}
\usepackage{tcolorbox}
\usepackage{xcolor}
\usepackage{soul}
\usepackage{forest}
\usetikzlibrary{shadows}
\usepackage{subcaption}
\usepackage[belowskip=-15pt,aboveskip=0pt]{caption}
\usepackage{makecell}
\usepackage{comment}
\usepackage{algorithm}
\usepackage{algpseudocode}

\usepackage{wrapfig}

\newcommand{\showComments}{yes}
\newcommand{\submit}{no}   
\newcommand{\note}[2]{
  \ifthenelse{\equal{\submit}{yes}}{}{%
    \ifthenelse{\equal{\showComments}{yes}}{\textcolor{#1}{#2}}{}
  }
}
\def\tsc#1{\csdef{#1}{\textsc{\lowercase{#1}}\xspace}}
\newcommand{\zou}[1]{\note{magenta}{[Zou: #1]}}
\newcommand{\NN}[1]{{\color{rgb:blue,5;red,5;white,4}NN: #1}}
\newcommand{\theprojectname}{MLLM-Fed-Health}
\newcommand{\tikzxmark}{%
\tikz[scale=0.23] {
    \draw[line width=0.7,line cap=round] (0,0) to [bend left=6] (1,1);
    \draw[line width=0.7,line cap=round] (0.2,0.95) to [bend right=3] (0.8,0.05);
}}
\tsc{WGM}
\tsc{QE}
\tsc{EP}
\tsc{PMS}
\tsc{BEC}
\tsc{DE}

\begin{document}
\let\WriteBookmarks\relax
\def\floatpagepagefraction{1}
\def\textpagefraction{.001}
\shorttitle{}

\title [mode = title]{\theprojectname: Federated Multimodal Learning for Multilabel Thoracic Disease Classification with LLaVA-Med}

\affiliation[1]{%
    organization={Department of Computer Information Systems, Texas A\&M University-Central Texas},
    city={Killeen},
    state={TX},
    country={USA}
}

\affiliation[2]{%
    organization={Arizona State University},
    city={Tempe},
    state={AZ},
    country={USA}
}
\affiliation[3]{%
    organization={Louisiana State University},
    city={Baton Rouge},
    state={LA},
    country={USA}
}

\author[1]{Deepti Gupta}[orcid=0000-0001-7844-9092]
\author[2]{Lulu Xie}
\author[1]{Akshay Mhatre}
\author[3]{Noujoud Nader}
\author[1]{Lavanya Elluri}
\author[2]{Jia Zou}

\maketitle

\begin{abstract}
Automated classification of thoracic findings from multimodal clinical data holds substantial value for healthcare applications, yet collaborative model training is challenged by data heterogeneity and patient privacy requirements. This study presents MLLM-Fed-Health, a federated multimodal learning framework for report-informed multilabel classification of 14 thoracic labels. Leveraging chest X-rays, radiology reports, and structured patient metadata from the MIMIC database family, we compare three feature-extraction pipelines: a baseline combining independent unimodal encoders (DenseNet-121 and BioBERT), a general-purpose vision-language model (LLaVA), and its medically specialized counterpart (LLaVA-Med) for joint image-text encoding. The baseline and LLaVA-Med are evaluated across seven federated aggregation strategies, and LLaVA under FedAvg. All pipelines employ frozen pretrained encoders and lightweight federated classification heads, eliminating the need to share raw patient data during collaborative training. Experiments on subject-wise partitions across five simulated clients show that LLaVA-Med outperforms the baseline under most evaluated aggregation strategies. Under FedAvg, LLaVA-Med achieves 98.53\% micro F1, 97.63\% macro F1, and 98.68\% AUROC, outperforming the baseline by 4.50, 7.52, and 9.43 percentage points, respectively. LLaVA recovers about 90\% of this gain (98.08\%, 96.86\%, and 97.89\%), with medical specialization adding a further 0.45 to 0.79 points. FedAvg yields the best performance for LLaVA-Med, while SCAFFOLD yields the best reported baseline results. These findings indicate that joint vision-language encoding is the main source of improvement in federated multimodal classification, with medical-domain pretraining providing a smaller additional benefit, and they provide empirical insights into the interplay between representation quality and federated optimization in privacy-conscious healthcare applications.
\end{abstract}

\begin{keywords}

\end{keywords}
\input{Introduction}

\input{BackgroundRelatedWork}
\input{Threat}

\input{Proposed}

\input{Dataset}
\input{Results2}
\input{Conclusion}


\bibliographystyle{cas-model2-names}

\bibliography{bibliography}

\end{document}

%% file: Introduction.tex
\section{Introduction}
\label{Intro}

The automation of clinical diagnosis from medical imaging has 
emerged as one of the most impactful applications of Artificial Intelligence (AI) in modern healthcare. Among various medical imaging modalities, chest X-rays (CXRs) remain the most frequently performed diagnostic imaging procedure worldwide, playing a central role in the detection of a wide range of thoracic conditions, including pneumonia, pleural effusion, cardiomegaly, and atelectasis. However, the interpretation of CXRs is time-intensive, subject to inter-reader variability, and increasingly strained by growing clinical workloads~\cite{rajpurkar2017chexnet}. This has motivated substantial research interest in developing 
automated, AI-driven systems capable of reliably classifying 
multiple thoracic diseases from chest radiographs. The rapid 
proliferation of AI-powered clinical tools is further 
underscored by broader trends in smart healthcare: according 
to forecasts from Gartner\footnote{https://www.gartner.com/en/documents/5378463}, global spending by healthcare organizations on connected medical technologies is expected to reach \$54 billion by 2029, reflecting the growing institutional commitment to data-driven clinical  decision-making.

A key challenge in building such systems lies in the 
multimodal nature of clinical data. In practice, a diagnostic 
decision is rarely based on imaging alone; it is informed by 
free-text radiology reports, structured patient demographics, 
and hospital admission context. Effectively integrating these 
heterogeneous modalities including visual, textual, and structured into a unified representation is essential for building 
clinically meaningful classifiers. Multimodal Machine 
Learning (ML), as elaborated by Baltrusaitis et al.~\cite{baltruvsaitis2018multimodal} 
and Morency et al.~\cite{morency2022tutorial}, focuses on 
constructing models that can analyze and learn correlations 
across diverse data types, a paradigm directly applicable 
to the fusion of chest imaging, radiology language, and 
patient metadata. 
Recent advances in vision-language models (VLMs) have opened promising avenues for joint multimodal representation learning. General-purpose models such as LLaVA~\cite{liu2023visual} process an image and its accompanying text jointly, and medically adapted models such as LLaVA-Med~\cite{li2023llava}, Med-Flamingo~\cite{moor2023med}, Med-PaLM M~\cite{tu2024towards}, and BioMedCLIP~\cite{zhang2023biomedclip} demonstrate different approaches to integrating visual and textual information for medical understanding. Whether medical adaptation yields better features for a downstream federated classifier than a general-purpose model is an empirical question that we examine in this work. 


A second, equally critical challenge concerns patient privacy. 
Medical imaging data is among the most sensitive categories 
of personal health information, and in real-world deployments, 
chest X-rays and associated clinical records are distributed 
across multiple hospitals and institutions. Centralizing such 
data for model training raises serious privacy, regulatory, 
and ethical concerns, particularly given mandates such as 
the U.S. Health Insurance Portability and Accountability Act 
(HIPAA), under which all records in widely used clinical 
benchmarks such as MIMIC must be de-identified before 
access is granted~\cite{johnson2020mimic}. Federated learning 
(FL)~\cite{mcmahan2017communication} addresses this by enabling 
collaborative model training across distributed clients, in this case, hospitals without requiring raw data to 
leave the local site. Each client trains on its own local 
data and shares only model updates, which are aggregated 
into a global model. Prior work has demonstrated the 
viability of this paradigm in healthcare settings: for 
instance, Gupta et al.~\cite{gupta2021hierarchical} 
developed a FL-based approach for anomaly 
detection in smart health environments, demonstrating that 
distributed training can preserve privacy while maintaining 
competitive model performance. The US National Institute 
of Standards and Technology (NIST)~\cite{cawthra1800securing} 
has similarly emphasized privacy-preserving distributed 
learning as a core component of secure healthcare 
infrastructure. These precedents motivate the adoption of 
federated learning as the training backbone of our framework.

\textbf{Challenge 1} arises from the heterogeneity of 
multimodal clinical data across hospital clients. In 
real-world medical environments, data collected across 
institutions is highly sensitive and inherently multimodal. 
Different hospitals may have access to different combinations 
of modalities, some may have full radiology reports 
alongside imaging, while others may only have structured 
demographic records. Moreover, patient populations differ 
across sites, leading to non-IID (non-independent and 
identically distributed) data distributions, a well-known 
challenge in FL that can degrade the 
performance of standard aggregation strategies. This 
statistical heterogeneity is further amplified in 
multimodal settings, where not only the label distributions 
but also the modality compositions may vary across 
clients~\cite{baltruvsaitis2018multimodal}. In this study every client holds all three modalities, and we focus on the client-level variation that arises when patients are partitioned across sites; missing modalities are left to future work. This raises 
the first research question: \textit{How closely can a FL framework approach centralized training when multimodal clinical data, including chest X-ray images, radiology reports, and structured patient demographics, are distributed across multiple hospital clients, and which aggregation strategies are most reliable in this setting?}

\textbf{Challenge 2} concerns the quality of multimodal 
feature representations used within the federated pipeline. 
Traditional approaches extract image and text features 
independently using separate domain-specific models, such 
as DenseNet-121 for imaging and BioBERT for clinical text. 
While effective in isolation, these unimodal extractors do 
not capture cross-modal interactions, potentially limiting 
classification performance on conditions that require joint 
image-language reasoning. Furthermore, real-world clinical 
label distributions suffer from significant class imbalance: rare conditions such as fractures or lung 
lesions are far less frequent than common findings, making 
it difficult for the global model to learn consistent 
patterns for underrepresented classes. Vision-language models offer a unified 
embedding space that may better capture these fine-grained 
cross-modal relationships, and medical variants such as LLaVA-Med, pretrained on 
aligned biomedical image-text pairs, add domain knowledge on top of joint encoding. Comparing a medical vision-language model directly against unimodal encoders, however, confounds these two factors: an improvement could come from joint encoding, from medical-domain pretraining, or from both. This raises the second research 
question, in two parts: \textit{(a) Does replacing independent unimodal 
feature extractors with a joint vision-language model improve multilabel 
thoracic disease classification within a FL framework, and (b) does a medically specialized 
vision-language model (LLaVA-Med) improve further on its general-purpose counterpart (LLaVA)?}

To address both challenges, this paper proposes MLLM-Fed-Health, a 
\textbf{federated multimodal learning framework for 
multilabel thoracic disease classification}, evaluated 
under three embedding configurations: a \textit{baseline 
pipeline} using DenseNet-121 (pretrained on CheXpert) 
and 
BioBERT (pretrained on clinical notes) as separate image 
and text encoders, a \textit{LLaVA pipeline} using a general-purpose vision-language model for joint image-text encoding, and a \textit{LLaVA-Med pipeline} using 
its medically specialized counterpart. LLaVA serves as a control that separates the effect of joint vision-language encoding from the effect of medical-domain pretraining. In all three settings the pretrained encoders are frozen, and structured demographic features including gender, age, race, marital status, and 
insurance type, are represented via one-hot encodings 
and 
fused with the learned embeddings before being passed to a 
shared two-layer multilabel classifier head trained with 
binary cross-entropy loss. By keeping the fusion strategy 
and classifier architecture identical across the three 
pipelines, our comparison isolates the effect of 
the embedding method on classification performance. We further compare seven federated aggregation strategies (FedAvg, FedProx, FedNova, SCAFFOLD, FedAdam, FedYogi, and FedAdagrad) under subject-wise partitions across five simulated clients, with centralized training as a non-federated reference. The 
framework is evaluated in a report-informed setting on a richly annotated cohort derived 
from the MIMIC database family~\cite{johnson2020mimic}, one of 
the largest and most widely adopted open clinical 
benchmarks in AI research, containing de-identified 
electronic health records for over 383,000 patients 
admitted between 2008 and 2019. Specifically, we integrate 
chest X-ray images from MIMIC-CXR-JPG~\cite{johnson2019mimic}, 
free-text radiology reports from MIMIC-CXR~\cite{johnson2019mimic}, which together comprise over 370,000 radiograph-report 
pairs, and structured patient metadata from 
MIMIC-IV~\cite{johnson2020mimic}, across 14 clinically relevant 
thoracic conditions. Label reliability is ensured through 
a NegBio--CheXpert labeler agreement filtering step, 
retaining only studies where both automated labelers 
produce consistent annotations.

The key contributions of this work are summarized 
as follows:

\begin{itemize}

    \item We propose a federated multimodal learning 
    framework for multilabel thoracic disease 
    classification, enabling privacy-preserving 
    collaborative training across distributed hospital 
    clients without sharing raw patient data, in 
    compliance with healthcare privacy regulations 
    such as HIPAA.

    \item We design and compare three multimodal embedding 
    pipelines, a baseline using DenseNet-121 and BioBERT, 
    a general-purpose vision-language model (LLaVA), and a 
    medical vision-language model (LLaVA-Med), within a 
    unified federated classification framework, separating 
    the effect of joint vision-language encoding from that 
    of medical-domain pretraining across 14 thoracic conditions.

    \item We benchmark seven federated aggregation strategies 
    under identical subject-wise client partitions for the 
    baseline and LLaVA-Med pipelines, each with a single 
    standard configuration, against centralized training 
    as a reference.

    \item We construct a richly annotated multimodal 
    dataset from the MIMIC database family, integrating 
    chest X-ray images, free-text radiology reports, and 
    structured patient demographics into 222,554 training 
    and 3,269 test samples, with label reliability ensured 
    through a NegBio--CheXpert labeler agreement 
    filtering step.

    \item We show that joint vision-language encoding is 
    the main source of improvement: under FedAvg, LLaVA 
    raises micro F1, macro F1, and AUROC over the baseline 
    by 4.04, 6.75, and 8.64 points, and LLaVA-Med adds a 
    further 0.45, 0.77, and 0.79 points, while FedAvg 
    remains at most 1.94 points below centralized training 
    on these metrics for every pipeline.

    \item We provide a per-class F1 analysis 
    across 14 thoracic conditions for the baseline and 
    LLaVA-Med pipelines, offering fine-grained 
    insights into which conditions benefit most from 
    joint vision-language embeddings versus independent 
    unimodal encoders in a privacy-preserving federated 
    setting.

\end{itemize}

The remainder of this paper is organized as follows. Section~\ref{Background} presents the background and related work relevant to multimodal federated learning and medical vision-language models. Section~\ref{sec:proposed_framework} outlines our proposed framework, MLLM-Fed-Health, and Section~\ref{sec:procedure} describes its end-to-end procedure and the federated aggregation rules. Section~\ref{data} describes the dataset curation and pre-processing pipeline using the MIMIC database family. Section~\ref{sec:results} presents the experimental results and their scope. Finally, Section~\ref{sec:conclusion} concludes the paper and discusses future research directions.

%% file: BackgroundRelatedWork.tex
\section{Background and Related Work}
\label{Background}

\subsection{Large Language Models and Vision-Language Models}

LLMs represent a major breakthrough in AI, particularly in natural language processing (NLP). Models such as OpenAI's GPT~\cite{brown2020language} and 
Google's BERT~\cite{devlin2019bert} leverage deep learning  trained on vast corpora to interpret and generate human language with a strong grasp of contextual meaning and semantic structure. The foundational architecture underlying LLMs is the Transformer model, which utilizes self-attention 
mechanisms and feed-forward neural networks to capture long-range contextual word relationships~\cite{vaswani2017attention}. This innovation gave rise to autoregressive models like GPT, which generate text sequentially, and bidirectional models like BERT, which analyze context in both directions for 
deeper language comprehension. A key strength of LLMs lies in their ability to generalize to new tasks using only a handful of examples (few-shot) or none at all (zero-shot)~\cite{brown2020language, sanh2021multitask}, leveraging their broad pretraining to perform well without extensive task-specific fine-tuning. Their versatility extends across language translation, text summarization, 
and question-answering~\cite{raffel2020exploring}.

Building on the success of LLMs, Multimodal Large Language Models (MLLMs) extend these capabilities to jointly process and integrate multiple data types, most notably, images and natural language text~\cite{wang2024comprehensive}. By 
synthesizing information across modalities, MLLMs achieve a more comprehensive understanding than single-modality systems, enabling richer cross-modal reasoning~\cite{zhang2024mm}. This paradigm is directly relevant to our work, where the primary modalities are chest X-ray images and free-text radiology reports, a classical image-language pair well suited to vision-language modeling.

Recent work on Large Vision-Language Models (LVLMs)~\cite{zhu2023minigpt} has driven substantial progress in this area. Visual ChatGPT~\cite{wu2023visual} 
integrates multiple visual foundation models to handle complex visual tasks through iterative feedback, aligning visual and textual modalities. MM-REACT~\cite{yang2023mm} combines ChatGPT with visual models for multimodal 
reasoning within the Visual Question Answering (VQA) framework. BLIP-2~\cite{li2023blip}, distinguished by its Q-former module, achieves strong VQA results in both zero-shot and fine-tuned settings. LLaVA~\cite{liu2023visual} 
utilizes GPT-4-generated instruction tuning data for multi-turn visual question answering, employing a two-stage fine-tuning process that keeps the visual 
encoder fixed while training the language model. MiniGPT4~\cite{zhu2023minigpt}, built upon BLIP-2 and Vicuna~\cite{chiang2023vicuna}, further demonstrates 
strong image captioning and instruction-following capabilities via image-text pair fine-tuning.

Of particular relevance to our work is \textbf{LLaVA-Med}~\cite{li2023llava}, a medical adaptation of LLaVA trained on biomedical image-text pairs. LLaVA-Med 
is specifically designed to align clinical visual content with medical language, making it well-suited for tasks involving chest radiographs and radiology reports. Unlike general-purpose vision-language models, LLaVA-Med encodes both image and text within a shared medical semantic space, enabling the extraction of jointly aligned multimodal embeddings. In our framework, we leverage 
LLaVA-Med as a unified feature extractor for both modalities and compare its performance against a baseline that uses separate domain-specific encoders — 
DenseNet-121 for imaging and BioBERT for clinical text, to isolate the effect of joint versus independent multimodal encoding on downstream classification  performance.  Recent studies have explored a broad spectrum of trustworthy AI and cybersecurity challenges, including secure LLM deployment, agentic AI resilience, communication-efficient federated learning, privacy-preserving healthcare for cyber-physical systems~\cite{osmanoglu2026comprehensive,solanki2026policy,mhatremuc,karimsecuring,webb2026microbenchmarking,kavuri2026agentic,karim2026agent,karim2025securing,kulothungan2025towards,kulothungan2025ai,gupta2024blockchain}.

\begin{table*}[t]
\rowcolors{2}{gray!25}{white}
\centering
\caption{State-of-the-Art on Federated Learning with Applications in Anomaly Detection and Multimodal Processing}
\label{tab:llm_fl_studies}
\begin{tabular}{|p{3.2cm}|p{3.5cm}|p{3cm}|p{5cm}|}
\hline
\textbf{Study} & \textbf{Approach} & \textbf{Application} & \textbf{Highlights} \\
\hline
Mothukuri et al. (2021) \cite{mothukuri2021survey}& FL-based anomaly detection & IoT intrusion detection & Outperformed traditional ML; privacy-preserving and accurate. \\
\hline
Zhang et al. (2021) \cite{zhang2021deep} & Deep reinforcement learning (DRL) based FL anomaly detection & Industrial IoT (IIoT) & Created dependable universal AD model using DRL. \\
\hline
Sater et al. (2021) \cite{sater2021federated} & Privacy-preserving FL with stacked LSTM & Smart buildings & Validated on GE smart building datasets. \\
\hline
Truong et al. (2022) \cite{truong2022light} & Hybrid FL (autoencoder, transformer, Fourier mixing) & IIoT anomaly detection & Robust distributed AD framework. \\
\hline
Wang et al. (2021) \cite{wang2021non} & P2PK-SMOTE for supervised FL & Non-IID anomaly detection & Generates synthetic minority class data. \\
\hline
Schneble et al. (2019) \cite{schneble2019attack} & FL for anomaly detection & MCPS & Reduces communication and computation cost. \\
\hline
Xiong et al. (2022) \cite{xiong2022unified} & Unified co-attention FL framework & Multimodal FL & Fuses complementary modalities with co-attention. \\
\hline
Zhao et al. (2022) \cite{zhao2022multimodal}& Semi-supervised multimodal FL (autoencoders) & General multimodal FL & Multimodal FedAvg; local encoder aggregation. \\
\hline
Agbley et al. (2021) \cite{agbley2021multimodal}& FL on clinical and image data & Melanoma detection & Preserves privacy; uses multimodal fusion. \\
\hline
Feng et al. (2023) \cite{feng2023fedmultimodal}& FedMultimodal benchmark & Multimodal FL benchmarking & First FL benchmark suite for multimodal tasks. \\
\hline
Lin et al. (2023) \cite{lin2023federated} & MMFL survey & General MMFL challenges & Addresses FL challenges in multimodal contexts. \\
\hline
Wang and Yang (2025) \cite{wang2025design}& Distributed threat detection via multimodal FL & Security systems & Achieves 96.4\% accuracy with strong privacy guarantees. \\
\hline
Ma et al. (2022) \cite{ma2022privacy} & Federated Transformer for AD & Cloud manufacturing & Privacy-preserving Transformer model for FL anomaly detection. \\
\hline
Yang et al. (2024) \cite{yang2024ad}& AD-LLM Benchmark & Anomaly detection (zero-shot) & Benchmarks LLMs for AD; explores zero-shot detection. \\
\hline
 Xu et al. (2025) \cite{xu2024fedmllm} & FedMLLM  &Healthcare (LLM-based) & Multimodal LLM with federated setup for sensitive data. \\
\hline
\end{tabular}
\end{table*}

\subsection{Federated Learning for Privacy-Preserving 
Healthcare}

FL is a distributed ML paradigm in which a model is trained collaboratively  across multiple decentralized clients, such as hospitals or clinical sites, without requiring raw data to be shared or centralized~\cite{mcmahan2017communication}. Each client trains a local model on its own data and transmits only model updates (e.g., gradients or weights) to a central server, which aggregates them into a global model. This design is particularly well-suited to healthcare, where patient data is governed by strict privacy regulations such as HIPAA in the United States and GDPR in Europe, 
and where data-sharing agreements between institutions are often infeasible. By keeping sensitive clinical records local, FL enables multi-institutional collaboration without compromising patient confidentiality. Table~\ref{tab:llm_fl_studies} summarizes representative studies that apply FL to anomaly detection and multimodal processing.

Several studies have demonstrated the effectiveness of FL in privacy-sensitive medical settings. Agbley et al.~\cite{agbley2021multimodal} applied FL to melanoma detection by integrating skin lesion images and clinical data across distributed clients, showing that a global federated model can achieve competitive performance without centralizing sensitive patient records. Xu et al.~\cite{xu2024fedmllm} proposed FedMLLM, a federated MLLM framework designed for sensitive healthcare applications, demonstrating effective privacy-preserving capabilities across diverse clinical data types. These works establish that FL is not only viable but increasingly necessary in medical AI, particularly as models grow in complexity and data requirements.

A persistent challenge in federated healthcare 
settings is statistical heterogeneity, or non-IID 
data, where patient populations, disease prevalences, 
and available modalities differ across participating 
institutions. Standard FL aggregation strategies such 
as FedAvg~\cite{mcmahan2017communication} can degrade under these conditions. Wang et al.~\cite{wang2021non} addressed 
this through P2PK-SMOTE, a peer-to-peer algorithm that 
re-balances local training data by generating synthetic 
samples for minority classes, a technique relevant 
to our setting given the significant class imbalance 
across the 14 thoracic conditions in our dataset. 
Lin et al.~\cite{lin2023federated} provided a 
comprehensive survey of multimodal federated learning (MMFL), identifying non-IID data and modality heterogeneity as the two most critical open challenges in the field, both of which our framework directly addresses.

\subsubsection{Multimodal Federated Learning}
\label{sec:multimodal_fdl}

Beyond single-modality settings, a growing body of 
work has extended FL to multimodal scenarios. Xiong 
et al.~\cite{xiong2022unified} proposed a unified 
multimodal FL framework incorporating a co-attention 
mechanism to fuse complementary information across 
modalities with discrepant distributions. Zhao 
et al.~\cite{zhao2022multimodal} introduced a 
semi-supervised multimodal FL framework using 
autoencoders to extract shared representations across 
local data modalities, alongside a multimodal FedAvg 
algorithm for aggregating locally trained encoders. 
Feng et al.~\cite{feng2023fedmultimodal} introduced 
FedMultimodal, the first federated learning benchmark 
dedicated to multimodal tasks, spanning ten datasets 
and eight modalities, providing a structured end-to-end 
pipeline from data partitioning through model 
evaluation. Wang and Yang~\cite{wang2025design} 
developed a multimodal FL framework for distributed 
threat detection achieving 96.4\% accuracy, though 
without incorporating vision-language model embeddings.

Our work is most closely related to 
FedMLLM~\cite{xu2024fedmllm}, which also combines 
multimodal LLMs with federated learning in a 
healthcare context. However, our framework differs 
in two key respects: (1) we focus specifically on 
multilabel thoracic disease classification using 
chest X-ray images, radiology reports, and structured 
demographics from the MIMIC database, a well-defined 
clinical task with 14 target conditions, rather than 
a general-purpose healthcare LLM; and (2) we conduct 
a controlled comparative evaluation between a 
medically specialized vision-language model (LLaVA-Med) 
and a strong unimodal baseline (DenseNet-121 + BioBERT), 
directly isolating the contribution of joint 
image-language encoding within the federated pipeline.
Table~\ref{tab:comparison_frameworks} positions our framework 
against these related methods.

\subsection{Research Gap and Problem Statement}

Prior work on multimodal FL in healthcare has demonstrated the viability of distributed privacy-preserving training across clinical institutions. However, several important 
gaps remain. First, existing multimodal FL 
frameworks in healthcare have not systematically 
evaluated the impact of embedding strategy, specifically, whether jointly trained vision-language models yield better representations than independently trained unimodal encoders when features are fused for downstream classification. Second, most prior work focuses on single-disease or binary 
classification settings, whereas real-world thoracic 
radiology requires simultaneous prediction of 
multiple co-occurring conditions. Third, the 
incorporation of structured patient metadata 
(demographics, admission type) alongside imaging 
and text modalities in a federated multilabel 
setting remains underexplored.

To address these gaps, this paper proposes a 
federated multimodal learning framework for 
multilabel thoracic disease classification, 
integrating chest X-ray images, free-text radiology 
reports, and structured patient demographics. We 
conduct a controlled comparison between a baseline 
embedding pipeline (DenseNet-121 + BioBERT) and a 
medically specialized vision-language pipeline 
(LLaVA-Med) within a unified federated training 
setup, enabling privacy-preserving multi-hospital 
collaboration while systematically evaluating the 
role of joint multimodal encoding in clinical 
classification performance.

%% file: Threat.tex
\subsection{Design Challenges and Choices}\label{sec:challenges}

Federated multimodal learning in a multi-hospital setting must meet
four constraints at once. Each constraint below is paired with the
design choice in MLLM-Fed-Health that addresses it and with the part
of our evaluation that tests it.

\textbf{Challenge 1 -- Non-IID multimodal data across sites.}
Patient populations, imaging protocols, and documentation practices
differ across hospitals, so local label distributions and the
relationship between images, reports, and demographics vary from
client to client. Standard aggregation can degrade under such
heterogeneity. \emph{Design choice:} we evaluate under subject-wise
client partitions, which assign all studies of a patient to one client
and produce realistic non-IID distributions
(Section~\ref{sec:results}), and we compare seven aggregation
strategies, from FedAvg to variance-corrected (SCAFFOLD), proximal
(FedProx), normalized (FedNova), and adaptive server-side (FedAdam,
FedYogi, FedAdagrad) methods, under identical partitions
(Section~\ref{sec:aggcompare}).

\textbf{Challenge 2 -- Computational and memory limits at clinical
sites.} Medical vision-language models such as LLaVA-Med have billions
of parameters, and fine-tuning them at every hospital is infeasible on
typical clinical hardware. \emph{Design choice:} the foundation
encoders are frozen and run once per study as feature extractors;
each client trains only a lightweight two-layer classification head
on the extracted embeddings (Sections~\ref{sec:representation}
and~\ref{sec:head}). This decouples model capacity from the per-site
training footprint and lets us compare encoders (LLaVA-Med versus
DenseNet-121 + BioBERT) with the federated procedure held fixed.

\textbf{Challenge 3 -- Communication cost.} Transmitting full model
updates over many federated rounds is bandwidth-intensive.
\emph{Design choice:} because only the classification head is trained,
each round exchanges the head's parameters rather than a
multi-billion-parameter model, which keeps per-round communication
small regardless of the encoder's size
(Section~\ref{sec:procedure}). Compression of updates and robust
aggregation against faulty or adversarial clients are outside the
scope of this study.

\textbf{Challenge 4 -- Client drift.} When clients train on different
distributions, local updates pull in conflicting directions and slow
or destabilize convergence. \emph{Design choice:} SCAFFOLD corrects
client updates with control variates, and the FedOpt family applies
server-side momentum and adaptive scaling
(Section~\ref{sec:aggregation}); our comparison measures whether
these corrections pay off over plain averaging on subject-wise
partitions, and at what sensitivity to configuration
(Sections~\ref{sec:aggcompare} and~\ref{sec:scope}).

%% file: Proposed.tex
\begin{table*}[t]
\centering
\caption{Comparison of Our Framework with Multimodal Federated Learning-Based Anomaly Detection Methods 
}
\label{tab:comparison_frameworks}
\rowcolors{2}{gray!25}{white}
\begin{tabular}{lccccc}
\toprule

\textbf{Method} & \makecell{Multimodal\\ Input} & \makecell{LLM\\based} & \makecell{Privacy\\Preserving} & \makecell{Optimized\\ Training} & \makecell{Real-world\\ Use Case} \\

\hline
~\cite{xiong2022unified} & \checkmark & \tikzxmark & \checkmark & \tikzxmark & \tikzxmark \\
~\cite{zhao2022multimodal} & \checkmark & \tikzxmark & \checkmark & \tikzxmark & \tikzxmark \\
~\cite{agbley2021multimodal} & \checkmark & \tikzxmark & \checkmark & \tikzxmark & \checkmark \\
~\cite{xu2024fedmllm} & \checkmark & \checkmark & \checkmark & \checkmark & \checkmark \\
~\cite{yang2024ad} & \tikzxmark & \checkmark & $\sim$ & $\sim$ & \tikzxmark \\
\hline
\textbf{Ours} & \checkmark & \checkmark & \checkmark & \checkmark & \checkmark \\
\bottomrule
\end{tabular}
\end{table*}

\section{Proposed Framework: MLLM-Fed-Health}
\label{sec:proposed_framework}

To address the challenges outlined in Section~\ref{sec:challenges}, we propose \textbf{MLLM-Fed-Health}. The primary objective of our framework is privacy-preserving multilabel thoracic disease classification across $C=14$ target conditions, leveraging chest radiographs, free-text radiology reports, and structured patient demographics distributed across decentralized clinical clients.  This proposed model includes three different phases:  local feature extraction, federated head training, and server-side aggregation (Section~\ref{sec:procedure}), and this section defines the representations, head, and rules they use.


\subsection{Multimodal Representation and Local Client Optimization}\label{sec:representation}
Let $K$ represent the set of decentralized hospital nodes. Each client $k \in K$ possesses a local dataset $\mathcal{D}_k = \{(x_{i,\text{img}}, x_{i,\text{txt}}, x_{i,\text{demo}}, y_i)\}_{i=1}^{N_k}$, where $y_i \in \{0, 1\}^C$ denotes the binary multilabel vector for 14 thoracic conditions.

To systematically isolate the representational efficacy of joint vision-language encoding against standard unimodal architectures, we formulate two parallel feature extraction pipelines:

\subsubsection{Medically Specialized Vision-Language Pipeline (LLaVA-Med)}
For client $k$, paired chest X-rays $x_{\text{img}}$ and radiology reports $x_{\text{txt}}$ are processed through the frozen LLaVA-Med backbone. The vision-language model projects both modalities into a shared $d$-dimensional joint semantic space:
\begin{equation}
    z_{\text{VL}} = f_{\text{LLaVA-Med}}(x_{\text{img}}, x_{\text{txt}}) \in \mathbb{R}^{d_{\text{VL}}}
\end{equation}
Structured patient demographics $x_{\text{demo}}$ are encoded via an auxiliary multilayer perceptron (MLP) into $z_{\text{demo}} \in \mathbb{R}^{d_{\text{demo}}}$. The complete multimodal representation vector $Z_i$ is formed via feature concatenation:
\begin{equation}
    Z_i = \left[ z_{\text{VL}} \,\|\, z_{\text{demo}} \right]
\end{equation}

\subsubsection{Baseline Unimodal Pipeline (DenseNet-121 + BioBERT)}
As a benchmark control, raw visual features are independently extracted using a DenseNet-121 backbone pretrained on ImageNet ($z_{\text{img}} = f_{\text{DenseNet}}(x_{\text{img}})$), while text reports are encoded using BioBERT ($z_{\text{txt}} = f_{\text{BioBERT}}(x_{\text{txt}})$). The unimodal representations are concatenated alongside demographics:
\begin{equation}
    Z_i^{\text{base}} = \left[ z_{\text{img}} \,\|\, z_{\text{txt}} \,\|\, z_{\text{demo}} \right]
\end{equation}

\subsubsection{Local Head Training}\label{sec:head}
During local training round $t$, each client $k$ freezes the feature extractors and optimizes only the parameters $W_k$ of a lightweight two-layer binary cross-entropy (BCE) classification head:
\begin{equation}
    \mathcal{L}_{\text{BCE}}(W_k) = -\frac{1}{N_k} \sum_{i=1}^{N_k} \sum_{c=1}^{C} \left[ y_{i,c} \log \hat{y}_{i,c} + (1 - y_{i,c}) \log (1 - \hat{y}_{i,c}) \right]
\end{equation}
where $\hat{y}_{i,c} = \sigma(f_{\text{head}}(Z_i; W_k))$. Local parameter updates $\Delta W_k^{(t)} = W_k^{(t)} - W_{\text{global}}^{(t)}$ are transmitted to the server.

\subsection{Federated Aggregation and Variance Reduction}\label{sec:aggregation}
To determine the optimal synchronization mechanics for non-IID clinical distributions, the federated server aggregates client updates $\Delta W_k^{(t)}$ using three distinct algorithmic paradigms (the full set of seven aggregation rules is given in Section~\ref{sec:optimizers}):

\subsubsection{Standard Federated Averaging (FedAvg)}
Serves as the baseline aggregation strategy, computing a sample-weighted average of local classification head parameters:
\begin{equation}
    W_{\text{global}}^{(t+1)} = \sum_{k=1}^{|K|} \frac{N_k}{N_{\text{total}}} W_k^{(t+1)}
\end{equation}

\subsubsection{Adaptive Server-Side Optimization (FedOpt / FedAdam)}
To counteract update variance across clients, FedOpt treats the
negative of the aggregated client update as a server pseudo-gradient.
Let $\Delta W^{(t)} = \sum_{k=1}^{|K|} \frac{N_k}{N_{\text{total}}}
\Delta W_k^{(t)}$ and $g^{(t)} = -\Delta W^{(t)}$; since
$\Delta W^{(t)}$ points from the global head toward the clients'
heads, a descent step on $g^{(t)}$ moves the global head toward them.
The server applies momentum ($m^{(t)}$) and adaptive second-moment
scaling ($v^{(t)}$):
\begin{equation}
    m^{(t+1)} = \beta_1 m^{(t)} + (1 - \beta_1)\, g^{(t)}
\end{equation}
\begin{equation}
    v^{(t+1)} = \beta_2 v^{(t)} + (1 - \beta_2) \left(g^{(t)}\right)^2
\end{equation}
\begin{equation}
    W_{\text{global}}^{(t+1)} = W_{\text{global}}^{(t)} - \eta_s \frac{m^{(t+1)}}{\sqrt{v^{(t+1)}} + \epsilon}
\end{equation}

\subsubsection{Control-Variate Variance Reduction (SCAFFOLD)}
To directly combat client drift resulting from subject-wise non-IID hospital partitions, SCAFFOLD incorporates client control variates $c_k$ and a global control variate $c_{\text{global}}$. Local parameter optimization is modified via variance correction:
\begin{equation}
    W_{k, j+1} = W_{k, j} - \eta_l \left( \nabla \mathcal{L}_{\text{BCE}}(W_{k, j}) - c_k + c_{\text{global}} \right)
    \label{eq:scaffold_local}
\end{equation}
This ensures that client update trajectories remain aligned toward the global optimum despite heterogeneous local label distributions.


\begin{algorithm}[!t]
\caption{MLLM-Fed-Health}
\label{alg:mllmfed}
\begin{algorithmic}[1]
\Require clients $k=1,\dots,K$ with local data $\mathcal{D}_k$; frozen
  encoder $f$; demographic encoder $g$; rounds $T$; local epochs $E$;
  batch size $B$; local learning rate $\eta_l$; server learning rate
  $\eta_s$ (FedOpt family); aggregation rule \textsc{Agg} from
  Section~\ref{sec:optimizers}
\State \textbf{Phase 1 (once, at each client):}
  $Z_i \gets [\,f(x_{i,\text{img}}, x_{i,\text{txt}}) \,\|\, g(x_{i,\text{demo}})\,]$
  for all $(x_i, y_i) \in \mathcal{D}_k$
\State Server initializes head $W^{(0)}_{\text{global}}$ and rule
  state: $m, v \gets 0$ (FedOpt family),
  $c_{\text{global}} \gets 0$ (SCAFFOLD), none otherwise
\State Each client initializes $c_k \gets 0$ (SCAFFOLD)
\For{$t = 0, \dots, T-1$}
  \State Server broadcasts $W^{(t)}_{\text{global}}$, and
    $c_{\text{global}}$ if SCAFFOLD
  \ForAll{clients $k$ in parallel}
    \State $W_{k,0} \gets W^{(t)}_{\text{global}}$;\;
      $\tau_k \gets E \lceil N_k / B \rceil$
    \For{$j = 0, \dots, \tau_k - 1$}
      \State $d \gets \nabla \mathcal{L}_{\text{BCE}}(W_{k,j})$ on the
        next minibatch of $\{(Z_i, y_i)\}$
      \State $d \gets d + \mu\,(W_{k,j} - W^{(t)}_{\text{global}})$
        if FedProx
      \State $d \gets d - c_k + c_{\text{global}}$ if SCAFFOLD
        (Equation~\ref{eq:scaffold_local})
      \State $W_{k,j+1} \gets W_{k,j} - \eta_l\, d$
    \EndFor
    \State $\Delta W_k \gets W_{k,\tau_k} - W^{(t)}_{\text{global}}$
    \If{SCAFFOLD}
      \State $c_k^{+} \gets c_k - c_{\text{global}} -
        \frac{1}{\tau_k \eta_l}\,\Delta W_k$;\;
        $\Delta c_k \gets c_k^{+} - c_k$;\; $c_k \gets c_k^{+}$
    \EndIf
    \State Send $(\Delta W_k,\ N_k,\ \tau_k,\ \Delta c_k)$ to the server
      ($\Delta c_k$ only under SCAFFOLD)
  \EndFor
  \State $\Delta W \gets \sum_k \frac{N_k}{N}\,\Delta W_k$
    \quad(FedNova: $\tau_{\text{eff}} \sum_k \frac{N_k}{N}\,\Delta W_k / \tau_k$,
    with $\tau_{\text{eff}} = \sum_k \frac{N_k}{N}\,\tau_k$)
  \If{FedAvg, FedProx, FedNova, or SCAFFOLD}
    \State $W^{(t+1)}_{\text{global}} \gets W^{(t)}_{\text{global}} + \Delta W$
  \Else \Comment{FedOpt family}
    \State $g \gets -\Delta W$
    \State $m \gets \beta_1 m + (1-\beta_1)\, g$
    \State $v \gets$ \textsc{Moment}$(v, g)$ by the member's rule:
      $\beta_2 v + (1-\beta_2) g^2$ (FedAdam);
      $v - (1-\beta_2)\, g^2 \odot \operatorname{sign}(v - g^2)$ (FedYogi);
      $v + g^2$ (FedAdagrad)
    \State $W^{(t+1)}_{\text{global}} \gets W^{(t)}_{\text{global}}
      - \eta_s\, m / (\sqrt{v} + \epsilon)$
  \EndIf
  \If{SCAFFOLD}
    \State $c_{\text{global}} \gets c_{\text{global}} + \frac{1}{K}\sum_k \Delta c_k$
  \EndIf
\EndFor
\State \Return $W^{(T)}_{\text{global}}$
\end{algorithmic}
\end{algorithm}

\section{MLLM-Fed-Health: End-to-End Procedure}
\label{sec:procedure}

\begin{figure*}[t]
  \begin{center}
    \includegraphics[width=.9\textwidth, height=.37\textheight]{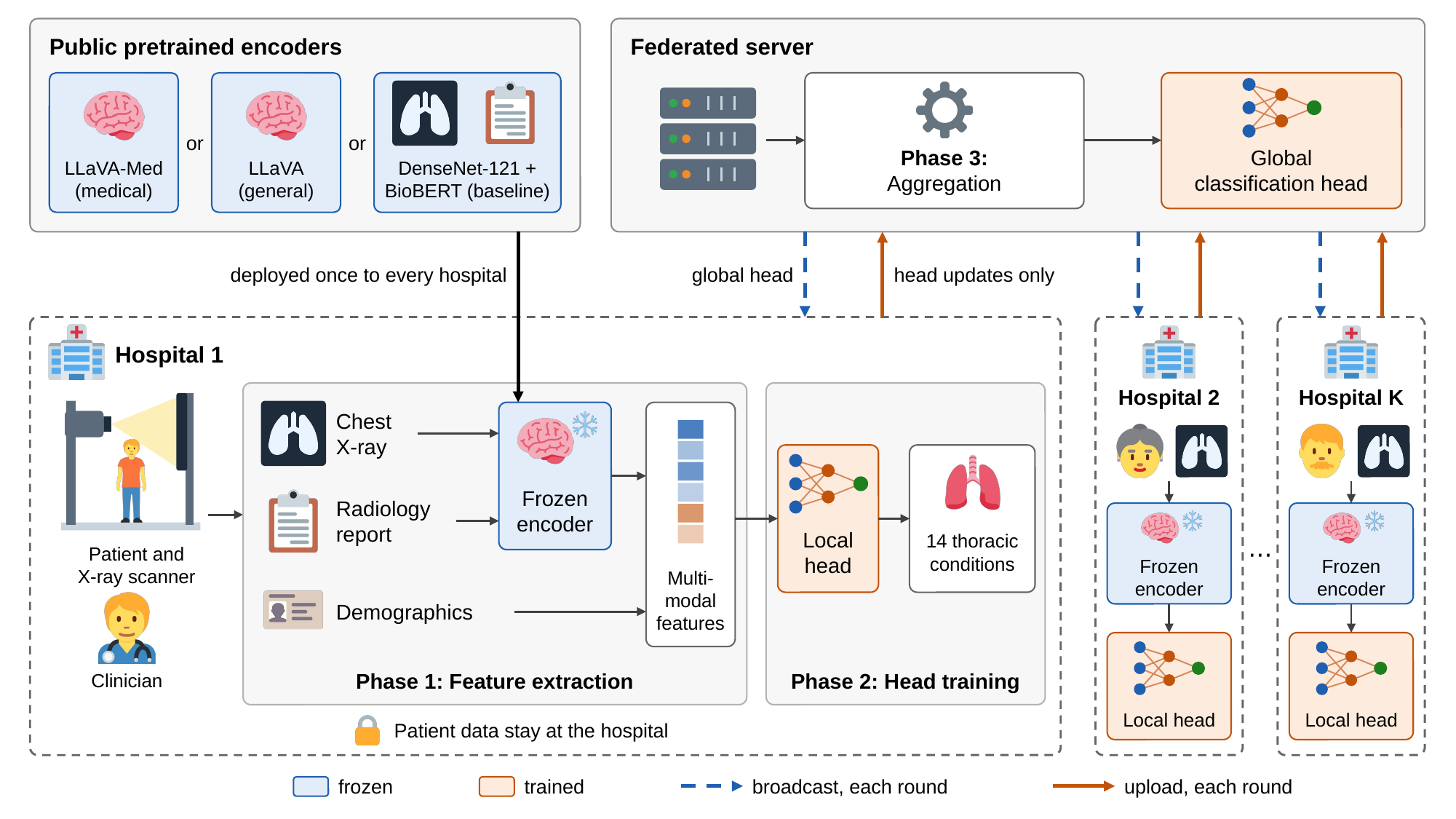}
  \end{center}
  \caption{MLLM-Fed-Health. Frozen foundation encoders run once at
  each hospital to produce multimodal embeddings; each hospital trains
  a lightweight classification head on its embeddings; the federated
  server aggregates the head updates $\Delta W_k$ with one of the rules
  of Section~\ref{sec:optimizers}, moving the global head toward the
  clients' heads: $W^{(t+1)} = W^{(t)} + \sum_k \frac{N_k}{N}\Delta W_k$
  for FedAvg, and a descent step at rate $\eta_s$ on the
  pseudo-gradient $-\sum_k \frac{N_k}{N}\Delta W_k$ for the FedOpt
  family.}
  \label{fig:Proposed_approach}
\end{figure*}

MLLM-Fed-Health trains a multilabel classifier over images, reports,
and demographics distributed across hospitals without moving raw data.
It runs in three phases (Figure~\ref{fig:Proposed_approach}): one-time
local feature extraction with frozen foundation encoders, federated
training of a lightweight classification head, and server-side
aggregation. Algorithm~\ref{alg:mllmfed} summarizes the procedure,
including the state that each aggregation rule keeps between rounds;
the representations, the head, and the aggregation rules are defined
in Section~\ref{sec:proposed_framework} and
Section~\ref{sec:optimizers}. Throughout, $\eta_l$ denotes the local
learning rate used by every client and $\eta_s$ the server learning
rate used by the FedOpt family.

\subsection{Phase 1: Local Multimodal Feature Extraction}
\label{sec:phase1}
Each client receives the public pretrained weights of the chosen
encoder pipeline, either LLaVA-Med or DenseNet-121 with BioBERT, and
runs it once, offline and in inference mode, over its own studies to
produce the multimodal representation $Z_i$ (LLaVA-Med pipeline) or
$Z_i^{\text{base}}$ (baseline pipeline) defined in
Section~\ref{sec:representation}. Raw images and reports never leave
the site; only the frozen encoders are distributed, and they are never
updated. Inference over a site's archive is a one-time cost on a
single GPU, which is feasible for a hospital data center where
fine-tuning a multi-billion-parameter model would not be. Demographic
attributes are encoded locally by the auxiliary MLP and appended to
the embedding. After this phase each client holds a table of
fixed-length embeddings and label vectors, and all subsequent
computation operates on that table.

\subsection{Phase 2: Federated Training of the Classification Head}
\label{sec:phase2}
The trainable model is the two-layer head of Section~\ref{sec:head},
identical across clients and across both encoder pipelines, so that
the encoders are the only variable in our comparison. In each round
$t$, the server broadcasts the global head
$W^{(t)}_{\text{global}}$; every client initializes its local head
from it and runs $E$ local epochs of minibatch SGD at learning rate
$\eta_l$ on the binary cross-entropy loss of Section~\ref{sec:head}
over its embedding table, which takes $\tau_k = E \lceil N_k / B
\rceil$ steps at batch size $B$. Two rules modify local training:
under FedProx the local loss carries the proximal term
$\frac{\mu}{2}\|W_k - W^{(t)}_{\text{global}}\|^2$, and under SCAFFOLD
every local step is corrected by the client's control variate $c_k$
and the global control variate $c_{\text{global}}$
(Section~\ref{sec:optimizers}). At the end of the round the client
returns its update
$\Delta W^{(t)}_k = W^{(t)}_k - W^{(t)}_{\text{global}}$, its sample
count $N_k$, its step count $\tau_k$, and, under SCAFFOLD, the change
$\Delta c_k$ in its control variate. Because only the head is trained,
each upload consists of the $P$ head parameters and two scalars,
about $4P$ bytes in single precision; under SCAFFOLD the
control-variate update $\Delta c_k$ has the same dimensionality as
the head, so the upload is about $8P$ bytes, and the download likewise
carries $c_{\text{global}}$ alongside $W^{(t)}_{\text{global}}$. In
every case the traffic is orders of magnitude smaller than the
encoder, and local training completes in minutes per round on
commodity hardware.

\subsection{Phase 3: Server-Side Aggregation}
\label{sec:phase3}
The server combines the client updates with one of the seven
aggregation rules of Section~\ref{sec:optimizers}, producing
$W^{(t+1)}_{\text{global}}$ and updating any state the rule keeps
between rounds: the momentum and second-moment buffers of the FedOpt
family, or the global control variate of SCAFFOLD. After $T$ rounds,
the global head is evaluated on the held-out test set at each client
and the client-averaged metrics are reported. Across all rules, the
data partition, local epochs, batch size, local learning rate, and
number of rounds are held fixed (Section~\ref{sec:results}), so that
differences in outcome are attributable to the aggregation rule alone.

\subsection{Federated Optimizers for Aggregation}
\label{sec:optimizers}
Throughout, $\Delta W_k^{(t)} = W_k^{(t)} - W^{(t)}_{\text{global}}$
is client $k$'s update, which points from the global head toward the
client's head, and $\Delta W^{(t)} = \sum_k \frac{n_k}{N}
\Delta W_k^{(t)}$ is the sample-weighted aggregate, with $n_k$ the
number of samples at client $k$ and $N = \sum_k n_k$. Every rule
below moves the global head in the direction of $\Delta W^{(t)}$; the
rules differ in where they intervene: in the local objective, in the
normalization of the updates, or in the server step.

In traditional federated learning, the most basic aggregation method
is Federated Averaging (FedAvg), where local model weights from $n$
clients are averaged in proportion to their data, presented in
Equation~\ref{eq: equation1}:
\begin{equation} W_{\text{global}}^{(t+1)} = \sum_{i=1}^{n} \frac{n_i}{N} w_i^{(t)} \label{eq: equation1}\end{equation}
where $w_i^{(t)}$ is the local model from client $i$ at round $t$.
Equivalently, $W_{\text{global}}^{(t+1)} = W_{\text{global}}^{(t)} +
\Delta W^{(t)}$. FedAvg assumes clients are statistically similar and
can suffer when data is non-IID, as under our subject-wise hospital
partitions.

\textbf{Local objective: FedProx.} FedProx keeps the averaging of
Equation~\ref{eq: equation1} but adds the proximal term
$\frac{\mu}{2}\|W_k - W^{(t)}_{\text{global}}\|^2$ to each client's
local loss, so that a local head cannot drift far from the global head
during its $E$ local epochs; the coefficient $\mu$ sets the strength
of the penalty.

\textbf{Update normalization: FedNova.} Clients with more data take
more local steps per round and would otherwise dominate the average.
FedNova divides each client's update by its step count before
weighting and rescales the aggregate by the data-weighted mean step
count,
\[
W_{\text{global}}^{(t+1)} = W_{\text{global}}^{(t)}
 + \tau_{\text{eff}} \sum_{k} \frac{n_k}{N}\,\frac{\Delta W_k^{(t)}}{\tau_k},
\qquad
\tau_{\text{eff}} = \sum_{k} \frac{n_k}{N}\,\tau_k,
\]
so that every client contributes in proportion to its data rather
than to its number of steps. Clients optimize the head with plain
minibatch SGD at learning rate $\eta_l$, for which this normalization
is exact; with a momentum-based local optimizer, FedNova's
normalization vector would instead accumulate the momentum weights
over the $\tau_k$ steps. Under the uneven partition, where $\tau_k$
varies with $n_k$, this is the rule that changes most.

FedAdam, FedYogi, and FedAdagrad scale this step by a second-moment
estimate $v^{(t)}$ and differ only in how $v^{(t)}$ is updated:
\[
\begin{aligned}
\text{FedAdam:}    &\quad v^{(t+1)} = \beta_2\, v^{(t)} + (1-\beta_2)\,\big(g^{(t)}\big)^2, \\
\text{FedYogi:}    &\quad v^{(t+1)} = v^{(t)} - (1-\beta_2)\,\big(g^{(t)}\big)^2 \\
                   &\qquad\qquad \odot \operatorname{sign}\!\big(v^{(t)} - (g^{(t)})^2\big), \\
\text{FedAdagrad:} &\quad v^{(t+1)} = v^{(t)} + \big(g^{(t)}\big)^2,
\end{aligned}
\]
after which all three apply the shared update
$W_{\text{global}}^{(t+1)} = W_{\text{global}}^{(t)} - \eta_s\,
m^{(t+1)} / \big(\sqrt{v^{(t+1)}} + \epsilon\big)$, with $\odot$ the
elementwise product. FedAdam's exponential moving average tracks
recent pseudo-gradients. FedYogi changes $v^{(t)}$ by the
gradient-dependent amount $(1-\beta_2)(g^{(t)})^2$, in the direction
that moves it toward $(g^{(t)})^2$; because the magnitude of the
change does not grow with the gap between $v^{(t)}$ and
$(g^{(t)})^2$, $v^{(t)}$ cannot collapse or jump in a single round
the way an exponential moving average can. FedAdagrad accumulates
without decay, so its effective step size decreases monotonically.
Because the shared update divides by $\sqrt{v^{(t)}} + \epsilon$ and
$v^{(t)}$ is small in the first rounds, the FedAdam step can be large
early in training unless $\epsilon$ is set accordingly, and the
sensitivity of the three members to $\eta_s$ and $\epsilon$ is
examined in Section~\ref{sec:aggcompare}.

\textbf{Local correction: SCAFFOLD.} SCAFFOLD addresses client drift,
the divergence of local updates under heterogeneous data, with a
control variate $c_k$ at each client and a global control variate
$c_{\text{global}}$ at the server, both initialized to zero. During
local training, the control variates correct the direction of each
local step, as given in Equation~\ref{eq:scaffold_local}: the gradient of the local loss
at step $j$ is replaced by
$\nabla \mathcal{L}_{\text{BCE}}(W_{k,j}) - c_k + c_{\text{global}}$
before the SGD step at rate $\eta_l$ is taken. At the end of the
round, client $k$ updates its control variate from the distance its
head traveled over its $\tau_k$ steps,
\[
c_k^{+} = c_k - c_{\text{global}}
 + \frac{1}{\tau_k\,\eta_l}\big(W_{\text{global}}^{(t)} - W_k\big),
\qquad
\Delta c_k = c_k^{+} - c_k,
\]
and returns $\Delta c_k$ together with its head update. The server
averages the head updates as in Equation~\ref{eq: equation1} and
updates the global control variate with the uniform average of the
clients' changes, as in the original algorithm,
\[
c_{\text{global}} \leftarrow c_{\text{global}} + \frac{1}{K}\sum_{k} \Delta c_k ,
\]
which under full participation leaves $c_{\text{global}}$ equal to the
mean of the client control variates. The head updates are weighted
by data size and the control variates are not; a data-weighted global
control variate, $c_{\text{global}} \leftarrow c_{\text{global}} +
\sum_k \frac{N_k}{N}\Delta c_k$, is the alternative, and the two
differ most under the uneven partition. This reduces the variance of
local updates and leads to faster and more stable convergence when
clients hold different distributions.

All seven rules operate on the same head updates and are run under
the same partition, rounds, local epochs, batch size, and local
learning rate $\eta_l$, each with a single standard configuration and
no per-method tuning (Section~\ref{sec:scope}), so that
Section~\ref{sec:results} compares the aggregation rules and nothing
else.

%% file: Dataset.tex
\section{Dataset}
\label{data}




\noindent In this study we are using the MIMIC (Medical Information Mart for Intensive Care) dataset. MIMIC is a large-scale, openly accessible clinical database developed by the MIT Laboratory for Computational Physiology. The most recent iteration, MIMIC-IV \cite{johnson2020mimic, mimiciv22, johnson2023mimic}, contains de-identified electronic health records (EHR) for over 383,000 patients admitted to the ICU or emergency department between 2008 and 2019, and has been widely adopted in AI and machine learning research due to its scale, rich multimodal structure, and standardized formatting \cite{elsharief2025medmod}. Complementing the structured EHR data, MIMIC-CXR \cite{johnson2019mimic} and MIMIC-CXR-JPG \cite{johnson2019mimic} extend the database with over 370,000 chest radiograph images paired with free-text radiology reports, enabling multimodal clinical learning. All records have been de-identified in accordance with the U.S. Health Insurance Portability and Accountability Act (HIPAA) Safe Harbor requirements, and access is granted through PhysioNet credentialing \cite{physionet_credentialing}.
We construct our dataset by integrating multiple components of the MIMIC database family. Specifically, we draw from \textbf{MIMIC-CXR-JPG} \cite{johnson2019mimic}, \textbf{MIMIC-CXR} \cite{johnson2019mimic}, and \textbf{MIMIC-IV} \cite{johnson2020mimic, johnson2023mimic, mimiciv22}, which together provide chest X-ray images, corresponding free-text radiology reports, and structured patient-level metadata. From MIMIC-IV, we utilize the \texttt{admissions} (\texttt{hadm}) and \texttt{patients} tables to enrich each imaging study with hospital admission context and basic patient demographics, including age, gender, and admission type.
For labeling, we rely on the automated annotations provided by MIMIC-CXR-JPG, namely the NegBio (\texttt{mimic-cxr-2.0.0-negbio.csv.gz}) and CheXpert (\texttt{mimic-cxr-2.0.0-chexpert.csv.gz}) label files. We consider a set of 14 clinically relevant thoracic conditions: \textit{Atelectasis, Cardiomegaly, Consolidation, Edema, Enlarged Cardiomediastinum, Fracture, Lung Lesion, Lung Opacity, Pleural Effusion, Pneumonia, Pneumothorax, Pleural Other, Support Devices}, and \textit{No Finding}.
To improve label reliability, we apply a \textbf{labeler agreement filtering} step, retaining only samples for which the NegBio and CheXpert annotations are in agreement. This filtering reduces label noise and ensures higher-quality ground truth for downstream model training and evaluation.
The train/test split is derived from the official MIMIC-CXR split file (\texttt{mimic-cxr-2.0.0-split.csv.gz}). After applying the agreement-based filtering, the final dataset comprises \textbf{222,554 
training samples} and \textbf{3,269 test samples}. Table~\ref{tab:mimic_sources} summarizes the three MIMIC data sources used in this study, along with their respective files, columns, and data modalities.

\begin{table*}[ht]
\centering
\caption{Overview of MIMIC data sources used in this study.}
\label{tab:mimic_sources}
\renewcommand{\arraystretch}{1.4}
\begin{tabular}{|l|p{4.2cm}|p{3.8cm}|p{4.2cm}|}
\hline
\textbf{} & \textbf{MIMIC-CXR-JPG} & \textbf{MIMIC-CXR} & \textbf{MIMIC-IV} \\
\hline
\textbf{Files used}
    & \texttt{mimic-cxr-2.0.0-negbio.csv.gz} \newline
      \texttt{mimic-cxr-2.0.0-chexpert.csv.gz} \newline
      \texttt{mimic-cxr-2.0.0-split.csv.gz} \newline
      CXR images (.jpg)
    & Free-text radiology reports (.txt)
    & \texttt{admissions} table (hadm) \newline
      \texttt{patients} table \\
\hline
\textbf{Columns used}
    & \texttt{subject\_id}, \texttt{study\_id}, \texttt{dicom\_id}, label columns, \texttt{split}
    & \texttt{subject\_id}, \texttt{study\_id}, report text (findings \& impression)
    & \texttt{subject\_id}, \texttt{hadm\_id}, \texttt{age}, \texttt{gender}, \texttt{ethnicity}, \texttt{admission\_type}, \texttt{discharge\_location} \\
\hline
\textbf{Data types}
    & Image, Labels, Structured
    & Free text
    & Structured \\
\hline
\textbf{Role in study}
    & Primary input (images) + ground-truth labels + train/test split
    & Textual clinical context for LLM input
    & Patient-level metadata to enrich samples \\
\hline
\end{tabular}
\end{table*}

%% file: Results2.tex
%
%
%

\section{Results}\label{sec:results}

We evaluated seven federated aggregation strategies (FedAvg, FedProx, FedNova, SCAFFOLD, FedAdam, FedYogi, and FedAdagrad) on the MIMIC multimodal dataset using three feature-extraction pipelines: a baseline classifier (DenseNet-121 + BioBERT + one-hot demographics), a general-purpose vision-language model (LLaVA), and its medically specialized counterpart (LLaVA-Med). LLaVA serves as a control that separates the effect of joint vision-language encoding from the effect of medical-domain pretraining; it was run centrally and with FedAvg, while the baseline and LLaVA-Med pipelines were run with all seven strategies. 
The data were partitioned across five clients using subject-ID-wise splitting, which prevents subject leakage and assigns each client a disjoint set of patients.

\subsection{Centralized Reference}\label{sec:centralized}

Table~\ref{tab:splits} reports the centralized (full dataset) results and the local per-node results for the even and uneven partitions. The centralized baseline achieved 94.83\% micro F1, 91.74\% macro F1, and 86.93\% AUROC; centralized LLaVA achieved 97.83\%, 96.83\%, and 96.55\%; and centralized LLaVA-Med achieved 99.58\%, 99.57\%, and 99.87\%. These serve as non-federated reference points. The ordering LLaVA-Med $>$ LLaVA $>$ baseline holds on all nine metrics. Replacing the independent unimodal encoders with LLaVA raises micro F1, macro F1, and AUROC by 3.00, 5.09, and 9.62 points, and medical specialization adds a further 1.75, 2.73, and 3.33 points. The per-node rows show how a model trained only on one node's data performs, 
and indicate that node size has a modest effect: in the uneven split, micro F1 rises from 96.17\% on the smallest node (14,807 samples) to 98.08\% on the largest (73,638 samples).

\begin{table*}[t]
\caption{Model performance under different data splits. Node rows report local per-node performance (all values in \%).}\label{tab:splits}
\centering\footnotesize
\setlength{\tabcolsep}{3.5pt}
\begin{tabular}{l r c c c c c c c c c}
\toprule
Setting & Train Size & Micro Acc & Micro Prec & Micro Rec & Micro F1 & Macro Acc & Macro Prec & Macro Rec & Macro F1 & AUROC \\
\midrule
\multicolumn{11}{c}{\textit{Full Dataset}} \\
Baseline  & 222,554 & 91.9009 & 93.2180 & 96.4900 & 94.8258 & 91.8518 & 90.2726 & 93.2933 & 91.7414 & 86.9276 \\
LLaVA     & 222,554 & 96.6448 & 97.3267 & 98.3389 & 97.8301 & 96.1987 & 96.7062 & 97.0467 & 96.8322 & 96.5479 \\
LLaVA-Med & 222,554 & 99.3939 & 99.5512 & 99.6028 & 99.5770 & 99.4800 & 99.6242 & 99.5142 & 99.5670 & 99.8748 \\
\midrule
\multicolumn{11}{c}{\textit{Even Split Across Nodes}} \\
Node 1 & 44,614 & 96.2400 & 96.9049 & 97.8756 & 97.3879 & 95.4330 & 95.5810 & 96.2768 & 95.9005 & 96.3433 \\
Node 2 & 44,481 & 96.1905 & 97.0800 & 97.6166 & 97.3476 & 95.7632 & 96.0952 & 95.8220 & 95.9380 & 96.7605 \\
Node 3 & 45,074 & 96.3389 & 97.0538 & 97.8584 & 97.4544 & 95.6083 & 96.0247 & 96.1932 & 96.0607 & 96.4865 \\
Node 4 & 43,708 & 96.4255 & 97.3816 & 97.6339 & 97.5075 & 95.8818 & 96.6572 & 95.6961 & 96.1469 & 96.9208 \\
Node 5 & 44,677 & 96.3636 & 97.2652 & 97.6684 & 97.4664 & 96.0958 & 96.7267 & 96.0835 & 96.3797 & 97.1273 \\
\midrule
\multicolumn{11}{c}{\textit{Uneven Split Across Nodes}} \\
Node 1 & 14,807 & 94.4960 & 95.7855 & 96.5630 & 96.1727 & 93.4894 & 94.0395 & 94.2954 & 94.1436 & 93.9668 \\
Node 2 & 29,806 & 95.6339 & 96.8465 & 97.0639 & 96.9551 & 94.8990 & 95.6445 & 94.8231 & 95.1727 & 96.1526 \\
Node 3 & 44,469 & 96.1657 & 96.5037 & 98.2038 & 97.3463 & 95.6819 & 95.2839 & 96.6995 & 95.9671 & 96.7801 \\
Node 4 & 59,834 & 96.8831 & 97.4144 & 98.2556 & 97.8332 & 96.6926 & 96.5962 & 97.1435 & 96.8523 & 96.4988 \\
Node 5 & 73,638 & 97.2542 & 98.0829 & 98.0829 & 98.0829 & 96.9395 & 97.4978 & 96.9274 & 97.1969 & 97.9331 \\
\bottomrule
\end{tabular}
\end{table*}

\subsection{Comparison of Aggregation Strategies}\label{sec:aggcompare}

Table~\ref{tab:fedavg_clients} reports the per-client FedAvg results for the three pipelines, and Table~\ref{tab:agg} summarizes the client-averaged results by aggregation method.

\begin{table*}[t]
\caption{Per-client FedAvg performance of the global model under the even subject-wise partition, for the three feature pipelines (all values in \%). The client mean is the unweighted average over the five nodes.}\label{tab:fedavg_clients}
\centering\footnotesize
\setlength{\tabcolsep}{3.5pt}
\begin{tabular}{l r c c c c c c c c c}
\toprule
Client & Train Size & Micro Acc & Micro Prec & Micro Rec & Micro F1 & Macro Acc & Macro Prec & Macro Rec & Macro F1 & AUROC \\
\midrule
\multicolumn{11}{c}{\textit{Baseline (DenseNet-121 + BioBERT)}} \\
Node 1 & 44,614 & 91.3228 & 92.9998 & 95.1413 & 94.0584 & 90.1634 & 89.5056 & 91.3632 & 90.2609 & 89.3129 \\
Node 2 & 44,481 & 91.2711 & 92.9551 & 95.2263 & 94.0770 & 90.1424 & 89.4461 & 91.1643 & 90.0966 & 89.1366 \\
Node 3 & 45,074 & 91.2782 & 92.9430 & 95.1309 & 94.0242 & 90.1523 & 89.4347 & 91.1076 & 90.0219 & 89.1116 \\
Node 4 & 43,708 & 91.2730 & 92.9550 & 95.1187 & 94.0244 & 90.1144 & 89.4586 & 91.0707 & 90.0794 & 89.6588 \\
Node 5 & 44,677 & 91.2191 & 92.8617 & 95.1268 & 93.9806 & 90.0017 & 89.2445 & 91.3318 & 90.1021 & 89.0528 \\
\textit{Client mean} & -- & 91.2728 & 92.9429 & 95.1488 & 94.0329 & 90.1148 & 89.4179 & 91.2075 & 90.1122 & 89.2545 \\
\midrule
\multicolumn{11}{c}{\textit{LLaVA}} \\
Node 1 & 44,614 & 97.2830 & 97.7377 & 98.5167 & 98.1257 & 96.6967 & 96.6078 & 97.4747 & 97.0334 & 97.9689 \\
Node 2 & 44,481 & 97.2033 & 97.7062 & 98.4697 & 98.0864 & 96.4781 & 96.3806 & 97.3192 & 96.8364 & 97.7111 \\
Node 3 & 45,074 & 97.2259 & 97.7095 & 98.4629 & 98.0847 & 96.5567 & 96.5691 & 97.1982 & 96.8714 & 98.0566 \\
Node 4 & 43,708 & 97.1056 & 97.5873 & 98.4236 & 98.0037 & 96.3566 & 96.2412 & 97.2203 & 96.7203 & 97.7395 \\
Node 5 & 44,677 & 97.2312 & 97.6969 & 98.4793 & 98.0865 & 96.4810 & 96.4247 & 97.3024 & 96.8517 & 97.9904 \\
\textit{Client mean} & -- & 97.2098 & 97.6875 & 98.4704 & 98.0774 & 96.5138 & 96.4447 & 97.3030 & 96.8626 & 97.8933 \\
\midrule
\multicolumn{11}{c}{\textit{LLaVA-Med}} \\
Node 1 & 44,614 & 97.9521 & 98.3060 & 98.8668 & 98.5856 & 97.5123 & 97.4687 & 98.0489 & 97.7543 & 98.7724 \\
Node 2 & 44,481 & 97.9066 & 98.2872 & 98.8466 & 98.5661 & 97.4063 & 97.4197 & 98.0292 & 97.7187 & 98.6663 \\
Node 3 & 45,074 & 97.8649 & 98.2376 & 98.8124 & 98.5242 & 97.4308 & 97.3547 & 97.9511 & 97.6473 & 98.7960 \\
Node 4 & 43,708 & 97.7394 & 98.1538 & 98.7250 & 98.4386 & 97.1106 & 97.0685 & 97.7406 & 97.3967 & 98.5737 \\
Node 5 & 44,677 & 97.8883 & 98.2549 & 98.8249 & 98.5391 & 97.3294 & 97.3716 & 97.9091 & 97.6359 & 98.6053 \\
\textit{Client mean} & -- & 97.8703 & 98.2479 & 98.8151 & 98.5307 & 97.3579 & 97.3366 & 97.9358 & 97.6306 & 98.6827 \\
\bottomrule
\end{tabular}
\end{table*}

\begin{table}[t]
\caption{Client-averaged federated performance (\%) by aggregation method. $^{\dagger}$Mean of the per-client values plotted in Fig.~\ref{fig:baseline_5clients_f1}, to two decimals. ``--'' marks values not reported. LLaVA was run with FedAvg only and is reported in Table~\ref{tab:fedavg_clients}.}\label{tab:agg}
\centering\scriptsize
\setlength{\tabcolsep}{3pt}
\resizebox{\columnwidth}{!}{%
\begin{tabular}{l c c c c c c}
\toprule
 & \multicolumn{3}{c}{Baseline} & \multicolumn{3}{c}{LLaVA-Med} \\
\cmidrule(lr){2-4}\cmidrule(lr){5-7}
Method & Micro F1 & Macro F1 & AUROC & Micro F1 & Macro F1 & AUROC \\
\midrule
Centralized & 94.8258 & 91.7414 & 86.9276 & 99.5770 & 99.5670 & 99.8748 \\
\midrule
FedAvg     & 94.0329 & 90.1122 & 89.2545 & \textbf{98.5307} & \textbf{97.6306} & \textbf{98.6827} \\
FedProx    & -- & 89.64$^{\dagger}$ & -- & 98.0811 & 97.1809 & 98.2320 \\
FedNova    & -- & 89.59$^{\dagger}$ & -- & 98.0303 & 97.1303 & 98.1835 \\
SCAFFOLD   & \textbf{94.1528} & \textbf{90.2021} & \textbf{89.2607} & 98.4234 & 97.5125 & 98.6718 \\
FedAdam    & -- & 89.97$^{\dagger}$ & -- & 89.6581 & 82.6337 & 67.1370 \\
FedYogi    & -- & 89.94$^{\dagger}$ & -- & 98.3785 & 97.3590 & 98.3922 \\
FedAdagrad & -- & 89.90$^{\dagger}$ & -- & 96.2166 & 93.8507 & 93.0628 \\
\bottomrule
\end{tabular}}
\end{table}

\begin{figure}[pos=htbp]
\centering
\includegraphics[width=\linewidth]{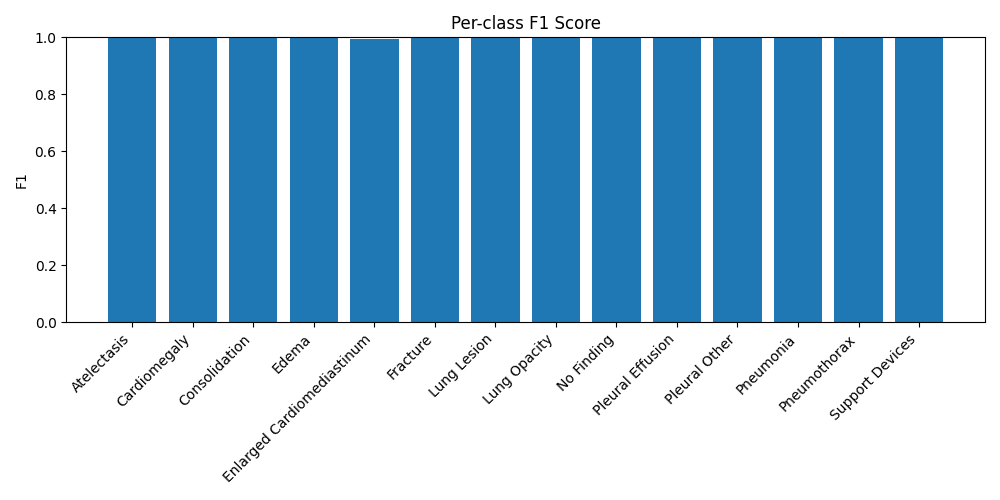}
\caption{Per-class F1 score comparison using LLaVA-Med embeddings.}
\label{fig:per_class_f1}

\end{figure}
\begin{figure}[pos=htbp]
\centering
\includegraphics[width=\linewidth]{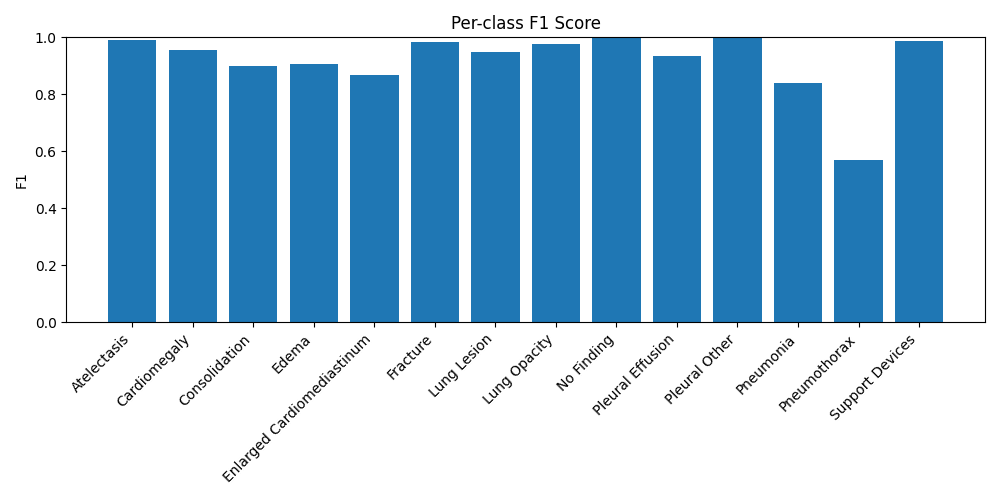}
\caption{Per-class F1 score comparison using baseline embeddings.}
\label{fig:per_class}
\end{figure}

\begin{figure}[pos=htbp]
    \centering
    \includegraphics[width=\columnwidth]{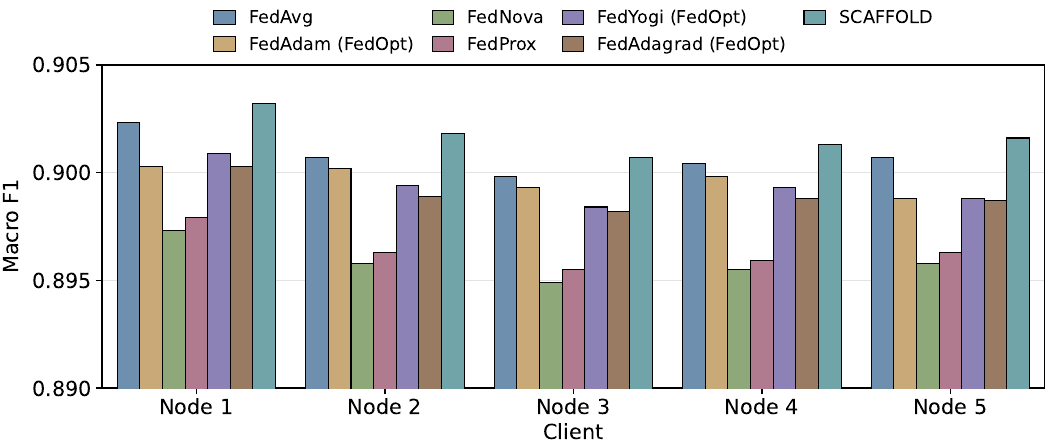}
    \caption{F1 Scores of the Baseline Classifier Model with 5 Client Nodes Across Different Aggregation Methods}
    \label{fig:baseline_5clients_f1}
\end{figure}

\begin{figure}[pos=htbp]
    \centering
    \includegraphics[width=\columnwidth]{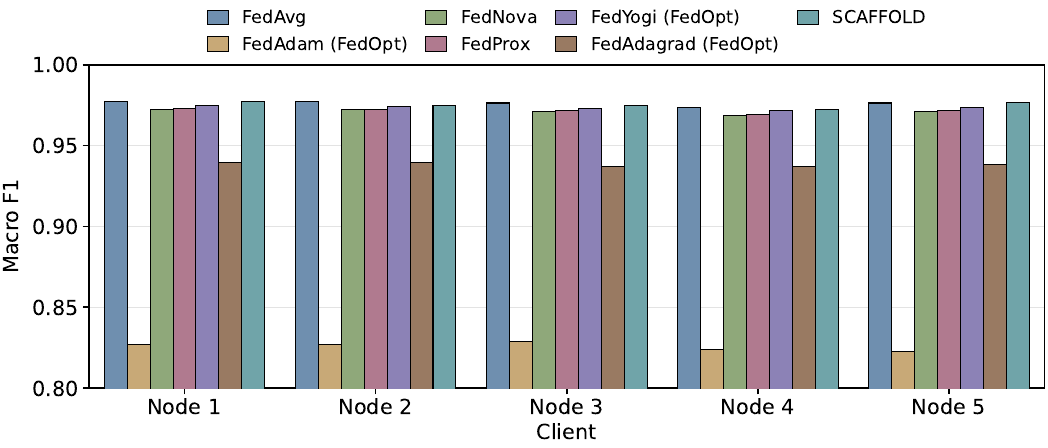}
    \caption{F1 Scores of the LLaVA-Med Model with 5 Client Nodes Across Different Aggregation Methods}
    \label{fig:LLaVAmed_5clients_f1}
\end{figure}

\textit{Federated versus centralized.} Federated training stayed close to centralized training for all three pipelines, but the direction of the gap was not uniform. For LLaVA-Med, the best federated result (FedAvg) was 1.05, 1.94, and 1.19 points below centralized micro F1, macro F1, and AUROC, respectively. For the baseline classifier, the best federated result (SCAFFOLD) was within 0.67 points of centralized micro F1 and 1.54 points of macro F1, while federated AUROC (89.26\%) exceeded the centralized value (86.93\%). For LLaVA, FedAvg matched or slightly exceeded the centralized run, by 0.25, 0.03, and 1.35 points on micro F1, macro F1, and AUROC, and was higher on eight of the nine metrics (macro precision being the exception). We do not read these cases as evidence that federation improves on pooled training: each configuration was run once, and the baseline AUROC and LLaVA results more plausibly reflect limited tuning of the centralized runs and run-to-run variation. 
The conservative conclusion is that FedAvg was at most 1.94 points below centralized training on the three headline metrics for every pipeline. Where a deficit appeared, it was larger for macro F1 than for micro F1, which suggests that subject-wise partitioning affects label-balanced performance, particularly on infrequent labels, more than overall sample-level performance.

The global model also behaved uniformly across clients. Under FedAvg, per-client micro F1 ranged over 93.98--94.08\% for the baseline, 98.00--98.13\% for LLaVA, and 98.44--98.59\% for LLaVA-Med, and no metric varied by more than 0.61 points across the five clients for any pipeline (Table~\ref{tab:fedavg_clients}). This narrow spread indicates that between-client heterogeneity under the even subject-wise partition is limited.

\textit{Effect of the representation.} The pipelines ranked in the same order as in the centralized setting, LLaVA-Med $>$ LLaVA $>$ baseline, on every metric and on every client. Under FedAvg, replacing the independent unimodal encoders with LLaVA raised micro F1 from 94.03\% to 98.08\%, macro F1 from 90.11\% to 96.86\%, and AUROC from 89.25\% to 97.89\%, gains of 4.04, 6.75, and 8.64 points. LLaVA-Med raised these further to 98.53\%, 97.63\%, and 98.68\%, an additional 0.45, 0.77, and 0.79 points. Joint vision-language encoding therefore accounts for about 90\% of the federated improvement over the baseline, and medical-domain pretraining for the remaining 10\%. In the centralized setting the contribution of specialization is larger (1.75 of the 4.75-point micro F1 improvement), so its advantage narrows under federation. For both vision-language models the gain over the baseline is larger for macro F1 than for micro F1, consistent with macro F1 weighting all labels equally and being more sensitive to class imbalance, and it is largest for AUROC. Taken together, the choice between joint and independent encoding mattered far more than the choice of aggregation method, whereas the choice between LLaVA and LLaVA-Med was of the same order as the differences among the well-behaved aggregation rules (98.03--98.53\% micro F1 for LLaVA-Med across FedAvg, FedProx, FedNova, SCAFFOLD, and FedYogi).

\textit{Aggregation methods.} The aggregation comparison covers the baseline and LLaVA-Med pipelines (Table~\ref{tab:agg}; Figures~\ref{fig:baseline_5clients_f1} and~\ref{fig:LLaVAmed_5clients_f1} show per-client macro F1 for each method). FedAvg gave the best LLaVA-Med result, indicating that client drift was not severe enough to defeat simple weighted averaging, in line with the narrow per-client spread above. SCAFFOLD gave the best baseline result (94.15\% vs.\ 94.03\% micro F1 for FedAvg) and was within 0.11 points of FedAvg on LLaVA-Med micro F1. FedYogi was the strongest FedOpt-family variant (98.38\% micro F1) and stayed close to FedAvg. FedProx and FedNova were slightly lower (about 98.0--98.1\% micro F1), so proximal regularization and update normalization offered no clear advantage in this setup. FedAdagrad was clearly weaker (96.22\% micro F1, 93.06\% AUROC), and FedAdam performed worst (89.66\% micro F1, 67.14\% AUROC), which is consistent with a server learning rate or adaptive scaling poorly matched to this setting rather than a limitation of FedOpt methods in general.

\textit{Per-class behavior.} Figures~\ref{fig:per_class_f1} and~\ref{fig:per_class} show per-class F1. With LLaVA-Med, all labels are close to 1.0. With the baseline, performance varies across labels: the lowest F1 is on Pneumothorax (approximately 0.57), followed by Pneumonia (approximately 0.84), with Enlarged Cardiomediastinum, Consolidation, and Edema in the range of roughly 0.87--0.91. These weaker labels account for most of the baseline's macro F1 gap.

\subsection{Scope of the Findings}\label{sec:scope}

Our evaluation is designed as a controlled, report-informed benchmark, and its findings should be read within three choices of scope.

\textit{Report-informed setting.} All three pipelines receive the radiology report together with the image, through LLaVA, LLaVA-Med, or BioBERT, and the labels are derived from the same reports by the NegBio and CheXpert labelers. This reflects workflows in which a report is already available, such as retrospective coding, auditing, and cohort construction, and it makes the comparison between pipelines input-matched: the gains of LLaVA and LLaVA-Med reflect better representations of identical inputs. Because the labels are largely recoverable from the report, the absolute scores describe this setting and represent an upper bound for image-centered diagnosis. For the same reason, the advantage of the vision-language models over the baseline may owe as much to a stronger encoding of the report text as to cross-modal alignment; image-only and text-only ablations, which we plan next, will quantify each modality's contribution.

\textit{High-confidence labels.} Retaining only studies on which both labelers agree yields a benchmark in which differences between methods reflect the models rather than label noise. The results therefore characterize studies with unambiguous automated labels; extending the evaluation to ambiguous cases and radiologist-verified labels is a natural next step.

\textit{Controlled comparison.} All seven aggregation strategies share the same splits, client partitions, and inputs, and each was run with a single standard configuration and no per-method tuning. Under these conditions FedAvg proved robust, while adaptive server optimizers, FedAdam in particular, were sensitive to their configuration; this is a practical observation for deployments where per-method tuning is rarely possible. LLaVA was evaluated with FedAvg only, so the aggregation comparison does not extend to it. We interpret differences of several points, not gaps of a few tenths, which multiple seeds will resolve. By this standard the advantage of either vision-language model over the baseline (4--9 points under FedAvg) is robust. The federated advantage of LLaVA-Med over LLaVA (0.45--0.79 points) is consistent in sign across all five clients and all nine metrics but comes from a single training run per pipeline, and it, like the cases in which federated results exceed centralized ones, awaits confirmation over multiple seeds.

%% file: Conclusion.tex

\section{Conclusion}\label{sec:conclusion}

We presented MLLM-Fed-Health, a federated multimodal framework for report-informed multilabel thoracic disease classification over 14 conditions, built from MIMIC-CXR-JPG, MIMIC-CXR, and MIMIC-IV with subject-wise client partitions. Comparing three feature pipelines, with seven aggregation strategies for the baseline and LLaVA-Med, we found that (i) both vision-language models outperformed the DenseNet-121/BioBERT baseline on every metric and every client, and joint vision-language encoding accounted for most of the gain: under FedAvg, general-purpose LLaVA improved micro F1, macro F1, and AUROC by 4.04, 6.75, and 8.64 points, and LLaVA-Med added a further 0.45, 0.77, and 0.79 points; (ii) FedAvg gave the best LLaVA-Med result (98.53\% micro F1, 97.63\% macro F1, 98.68\% AUROC) and was at most 1.94 points below centralized training on these metrics for every pipeline, while SCAFFOLD gave the best baseline result (94.15\%, 90.20\%, 89.26\%); and (iii) more complex aggregation did not reliably beat FedAvg, with FedAdam being unstable under our configuration. These results suggest that federated multimodal learning with frozen encoders and a lightweight shared head can approach centralized performance without sharing raw patient records, and that the choice between joint and independent encoding matters more than the choice of aggregation rule.

Several limits apply. Because the labels derive from report text that every pipeline also receives, samples were filtered for labeler agreement, and results come from a single run, the absolute numbers should be interpreted cautiously. In particular, the sub-point advantage of LLaVA-Med over LLaVA under federation, and the cases in which federated results exceeded centralized ones, await confirmation over multiple seeds. Performance was nearly uniform across clients, so the even subject-wise partition tests the aggregation strategies under limited heterogeneity, and LLaVA was evaluated with FedAvg only. Future work includes image-only and text-only ablations, multiple seeds, more heterogeneous client partitions, extending the aggregation comparison to LLaVA, handling of missing modalities, and parameter-efficient fine-tuning such as LoRA.

\vspace{0.5em}
\noindent\textbf{ACKNOWLEDGMENT} This work was partially supported by the National Science Foundation under Grant No. 2431531.